%% file: main.tex
\documentclass[10pt,twocolumn,letterpaper]{article}

\usepackage[pagenumbers]{cvpr} 

\input{preamble}
\definecolor{cvprblue}{rgb}{0.21,0.49,0.74}
\usepackage[pagebackref,breaklinks,colorlinks,allcolors=cvprblue]{hyperref}

\usepackage{amsmath}
\usepackage{algorithm}
\usepackage{algpseudocode}

\def\confName{CVPR}
\def\confYear{2027}

\title{Self-Induced Rectifying for Test-Time Visual Adaptation}

\author{%
  Chaoyang Wang$^{1}$\quad
  Shuohuan Wang$^{2}$\quad
  Zhenyu Zhang$^{2}$\quad
  Yunhai Tong$^{1}$\\
  $^{1}$Peking University \qquad
  $^{2}$Baidu\\
  \texttt{cywang@stu.pku.edu.cn} \\
}

\begin{document}
\twocolumn[{%
    \renewcommand{\twocolumn}[1][]{#1}%
    \maketitle
    \vspace{-3mm}
    \noindent\includegraphics[width=\textwidth]{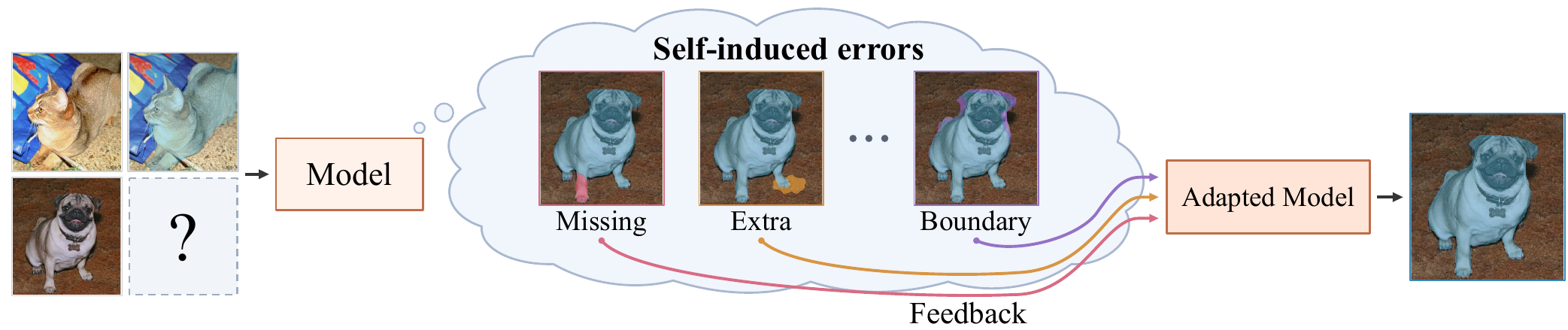}\par
    \captionsetup{hypcap=false}
    \captionof{figure}{\textbf{Adapting from self-induced prediction errors.}
    Given a visual demonstration and an unlabeled query, the model recursively
    feeds back its predictions to expose distinct error modes. The resulting
    states serve as visual contexts for adapting the model by reconstructing
    the known support output. The adapted model then predicts the query.
    Segmentation task is used for illustration.}
    \label{fig:teaser}
    \vspace{0.7cm}
}]

\input{sec/0_abstract}    
\input{sec/1_intro}

\input{sec/2_related_work}
\input{sec/3_method}
\input{sec/4_exp}
\input{sec/5_conclusion}

{
    \small
    \bibliographystyle{ieeenat_fullname}
    \bibliography{main}
}

\end{document}

%% file: sec/0_abstract.tex
\begin{abstract}

Visual in-context learning enables models to infer vision tasks from input--output support examples and apply them to query images.
We use this conditioning mechanism for test-time adaptation.
By feeding predictions back as visual context and alternating between support and query images, we form a prediction chain that exposes diverse model biases on the original images and task.
The diversity comes from the model's own predictions, whereas handcrafted perturbations can introduce additional biases specific to the chosen transformation.
We use ground-truth support outputs to supervise adaptation across the generated contexts, allowing the model to learn from multiple forms of its own prediction bias before making the final query prediction.
Extensive experiments on diverse benchmarks demonstrate consistent performance gains across tasks and backbones.

\end{abstract}

%% file: sec/1_intro.tex
\section{Introduction}
\label{sec:intro}

Visual in-context learning offers a flexible paradigm for performing diverse vision tasks with a single model~\cite{bar2022visual,wang2023images,bai2024sequential}.
Given support images paired with their task-specific outputs, the model infers the intended task and applies it to query images.
This formulation allows tasks to be specified through visual examples, reducing the need for separate models or task-specific fine-tuning.
Beyond specifying the task, support examples also provide supervision that could help correct the model's prediction biases on the current inputs.
This raises a natural question: how can the visual in-context conditioning mechanism be used for test-time adaptation, enabling the model to learn from the available examples and improve its query predictions?

Existing efforts improve visual in-context learning through demonstration selection~\cite{zhang2023makes,suo2024rethinking,xu2024towards}, prompt optimization~\cite{zhang2024instruct,hojel2024finding}, and aggregation across multiple contexts~\cite{wang2025embracing,zhang2025panicl,luo2026prompthub}.
These approaches primarily improve how task information is presented and combined, without explicitly creating diverse learning conditions to correct the model's own prediction errors.
VICT~\cite{xie2025test} further enables parameter adaptation through a support-supervised cycle-consistency objective.
An open question is how to expose diverse prediction biases that the available support supervision can correct.
The construction of such learning conditions remains less explored than selecting contexts or designing adaptation objectives.
Handcrafted perturbations offer an immediate source of diversity, but their variations are prescribed externally and need not reflect the model's intrinsic errors on the current task.
Perturbing images may introduce unrelated distribution shifts, while perturbing contextual outputs may distort the task information the examples convey.
Adaptation can consequently be directed toward correcting artificially introduced changes, limiting its relevance to the original prediction problem.
The challenge is therefore to expose diverse model-induced biases in the original images and task so that supervision can directly guide their correction.

Our key insight is that visual in-context conditioning itself provides diversity by exposing the model's intrinsic prediction biases.
Predicted outputs reflect both the intended task and the biases the model exhibits on the given images.
When these outputs are reused as visual context, they influence subsequent predictions, allowing different forms of bias to emerge under different conditioning contexts.
This exposes diverse, intrinsic prediction biases grounded in the original images and task, without prescribing additional transformations of the images or labels.
We then use the ground-truth support outputs to guide the model in correcting these biases across different contexts.

As illustrated in Figure~\ref{fig:teaser}, Visual Recurse follows an expose-then-refine framework that uses the model's own predictions to expose its biases and support supervision to guide their correction.
Starting from the labeled support example, we predict the query output and feed it back, together with the query image, as context for predicting the support output.
Repeating this exchange yields different predicted contexts through which the model exposes its own biases.
We then use these contexts to adapt the model under supervision from the ground-truth support output, learning to correct diverse biases while maintaining the same task objective.
The adapted model subsequently makes the final query prediction using the original support example.
Experiments across visual reasoning, dense prediction, and image restoration benchmarks demonstrate the effectiveness of learning from self-induced biases for test-time visual adaptation.

Our contributions are summarized as follows.
First, we introduce a perspective on test-time visual adaptation that exploits visual in-context conditioning to expose diverse, intrinsic prediction biases within the original task.
Second, we develop an expose-then-refine framework that constructs these biases through recursive prediction between support and query images and uses support ground truth to supervise their correction.
Third, we demonstrate the effectiveness of our approach across diverse visual benchmarks using two representative visual in-context learning models.

%% file: sec/2_related_work.tex
\section{Related Work}
\label{sec:related_work}

\subsection{Visual In-Context Learning}
Visual in-context learning enables a shared model to perform different vision tasks by conditioning its predictions on visual input--output examples.
Existing models implement this interface through masked image modeling~\cite{bar2022visual,wang2023images,wang2023seggpt,xu2023improv} or autoregressive prediction over visual sequences~\cite{bai2024sequential,guo2024data,lai2025unleashing,sun2025x}.
Diffusion-based approaches enable example-conditioned prediction through training on visual task demonstrations~\cite{wang2023context,chen2023improving,najdenkoska2024context,li2025visualcloze,jiang2025personalized,li2026viral} or modifying attention at inference time~\cite{gu2024analogist,oorloff2025stable}.
Temporal context provides another interface for video imitation~\cite{zhang2024video} and unified visual generation and editing~\cite{lin2025realgeneral,ye2025unic}.
Related visual task interfaces have also been developed for low-level image processing~\cite{liu2023unifying,chen2024learning} and image matting~\cite{guo2024context}.

Alongside model design, contextual prediction has been improved by retrieving or ranking demonstrations~\cite{zhang2023makes,suo2024rethinking,xu2024towards}, optimizing visual prompts or internal task representations~\cite{zhang2024instruct,hojel2024finding}, and aggregating information across prompts or predictions~\cite{sun2025exploring,wang2025embracing,zhang2025panicl,luo2026prompthub}.
Cross-domain benchmarks further examine how these capabilities transfer to new task and image distributions~\cite{halady2026quo}.
Our work uses the visual context interface to construct learning conditions from the model's own predictions and adapt its parameters using the available support targets.

\subsection{Test-Time Adaptation}
Test-time adaptation uses deployment-time information to update a pretrained model.
Test-time training~\cite{sun2020test} derives learning signals from self-supervised auxiliary tasks, and TTT-MAE~\cite{gandelsman2022test} uses masked image reconstruction to adapt to individual test inputs.
Other approaches optimize prediction-based objectives, including entropy minimization in Tent~\cite{wang2020tent} and the entropy of predictions averaged over augmented views in MEMO~\cite{zhang2022memo}.
These methods illustrate different ways of obtaining adaptation signals without access to test labels.

Visual in-context learning offers an additional source of task-specific supervision through the labeled support examples.
VICT~\cite{xie2025test} exploits this structure by first predicting the query output and then using the query--prediction pair as context to reconstruct the support output.
The reconstruction loss against the known support target provides a cycle-consistency objective for updating the model at test time.
Our method shares this support-supervised adaptation setting and focuses on the prediction conditions through which that supervision is applied.
Through recursive interactions between support and query predictions, we expose different model-induced prediction biases and use the support targets to learn their correction.

\begin{figure*}[ht]
\centering
\includegraphics[width=1.0\textwidth]{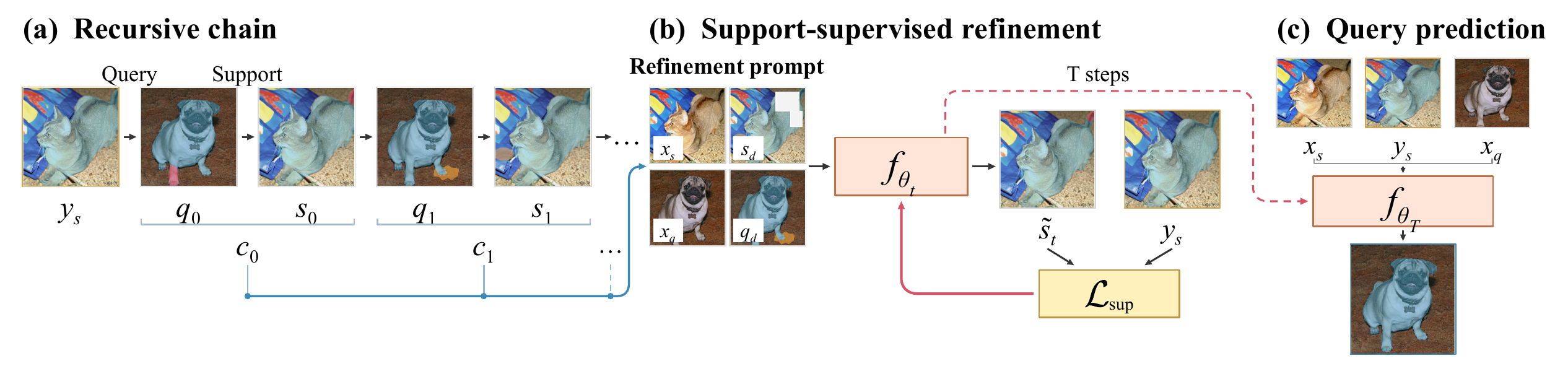}
\caption{\textbf{Overview of Visual Recurse.}
\textbf{(a) Recursive chain.} Starting from the support target $y_s$, the
frozen model alternates between query and support predictions, storing each
pair as a state $c_d=(q_d,s_d)$.
\textbf{(b) Support-supervised refinement.} We cycle through the stored
states to construct refinement prompts and update the model with a loss
$\mathcal{L}_{\mathrm{sup}}$ between the reconstructed support output
$\tilde{s}_t$ and $y_s$.
\textbf{(c) Query prediction.} After $T$ updates, the adapted model
$f_{\theta_T}$ predicts the output for $x_q$ conditioned on the original
support pair $(x_s,y_s)$. 
}
\label{fig:method}
\end{figure*}

\subsection{Iterative Refinement and Self-Improvement}
Reusing model-generated outputs can support both iterative inference and parameter learning.
In language models, Self-Refine~\cite{madaan2023self} revises outputs through self-generated feedback, while STaR~\cite{zelikman2022star} bootstraps training rationales using known answers.
SEAL~\cite{zweiger2025self} further learns to generate self-edits that specify material for model adaptation.
Related ideas have also been explored in vision.
Chain-of-Focus~\cite{zheng2025chain} constructs intermediate visual prompts using saliency cues, and Visual Self-Refinement~\cite{wang2025visual} trains a module to jointly correct the output tokens of a frozen autoregressive model using target-image supervision.
Diffusion Guided Chain-of-Vision~\cite{wang2026diffusion} uses diffusion-based inversion, latent interpolation, and denoising to construct intermediate visual sequences for training autoregressive vision models.
SMILE~\cite{zhao2026value} uses a vision-language model's past errors to build a pool of difficult demonstrations, which it retrieves based on the prediction for a new query.
Our work connects recursive visual prediction with test-time parameter adaptation within the current support--query task.
The intermediate predictions provide varied learning conditions, while the known support outputs anchor the corrections to be learned.

%% file: sec/3_method.tex
\section{Method}
\label{sec:method}

Visual Recurse separates test-time adaptation into recursive bias exposure and support-supervised refinement.
Figure~\ref{fig:method} illustrates the full procedure, and Algorithm~\ref{alg:visual_recurse} summarizes how the generated states adapt the model before its final query prediction.

\subsection{Problem Formulation}
\label{subsec:problem_formulation}

We consider visual in-context learning with a labeled support example $(x_s, y_s)$ and a query image $x_q$, where $y_s$ denotes the task-specific ground-truth output associated with $x_s$.
We present the formulation for one support pair for clarity; when additional demonstrations are provided, they are retained as fixed context and omitted from the notation.
Given a pretrained model $f_{\theta_0}$, the support pair specifies the task to be performed on the query image, yielding
\begin{equation}
    q_0 = f_{\theta_0}(x_q \mid x_s, y_s).
    \label{eq:initial_query_prediction}
\end{equation}
Our objective is to adapt the model to the current support--query pair at test time, using the available support ground truth as supervision.
After $T$ adaptation steps, the procedure produces updated parameters $\theta_T$, with which the final query prediction is obtained as
\begin{equation}
    \hat{y}_q^\star = f_{\theta_T}(x_q \mid x_s, y_s).
    \label{eq:final_query_prediction}
\end{equation}
To obtain $\theta_T$, we first expose diverse prediction biases through recursive visual conditioning and then refine the model under support supervision.

\subsection{Recursive Bias Exposure}
\label{subsec:bias_exposure}

As shown in Figure~\ref{fig:method}(a), we construct a prediction chain by alternating between support and query images, using each predicted output as visual context for the other image.
Starting from the initial query prediction $q_0$, we pair it with the query image to predict the support output,
\begin{equation}
    s_0 = f_{\theta_0}(x_s \mid x_q, q_0).
    \label{eq:initial_support_prediction}
\end{equation}
The resulting support prediction then serves as context for predicting the query in the next round.
Let $K$ denote the number of additional recursive rounds after this initial state, so that the complete chain contains $K+1$ states indexed from $0$ to $K$.
For $k = 1, \ldots, K$, we repeat this exchange as
\begin{equation}
    \begin{aligned}
        q_k &= f_{\theta_0}(x_q \mid x_s, s_{k-1}), \\
        s_k &= f_{\theta_0}(x_s \mid x_q, q_k).
    \end{aligned}
    \label{eq:recursive_prediction}
\end{equation}

Each round produces a pair of predicted outputs $c_k=(q_k,s_k)$, which we collect into an ordered bank of prediction states,
\begin{equation}
    \mathcal{B} = (c_0,c_1,\ldots,c_K).
    \label{eq:prediction_bank}
\end{equation}
Chain generation proceeds forward-only under the pretrained parameters $\theta_0$, decoupling bias exposure from subsequent gradient-based updates.

Recursive conditioning actively probes the model's prediction behavior on the test pair $(x_s, x_q)$.
In the initial pass, any discrepancy between $q_0$ and the intended task semantics alters the visual context $(x_q, q_0)$ used to infer $s_0$, which in turn shifts the task cues available for predicting $q_1$.
Repeating this feedback loop forces $f_{\theta_0}$ to reconcile its task priors with evolving contextual predictions across the support and query images.
Subtle misalignments in early predictions, such as incomplete foreground coverage, boundary drift, or task-inconsistent appearance, progressively surface as distinct error modes along the chain.
Consequently, the state bank $\mathcal{B}$ captures a structured set of intrinsic failure modes grounded directly in $(x_s, x_q)$, providing diverse conditioning contexts that can all be supervised against the shared support target $y_s$.

\subsection{Support-Supervised Refinement}
\label{subsec:support_refinement}

We use the prediction states in $\mathcal{B}$ to adapt the model under supervision from the support ground truth, as illustrated in Figure~\ref{fig:method}(b).
For a selected state $c_k=(q_k,s_k)$, the query image and its predicted output form the visual context, while the support prediction is partially masked.
Let $m$ denote a binary mask, where $m_p=1$ indicates that support pixel $p$ is hidden, and let $\mathcal{M}_m$ denote the corresponding masking operation.
The visible regions of $s_k$ provide additional conditioning for reconstructing the masked regions.
Making this partially observed support output explicit in the model notation, we write
\begin{equation}
    \tilde{s}_{\theta}^{(k,m)}
    =
    f_{\theta}\!\left(
        x_s, \mathcal{M}_m(s_k)
        \mid x_q, q_k
    \right).
    \label{eq:support_reconstruction}
\end{equation}

The generated predictions supply the conditioning information, while the ground-truth support output $y_s$ provides the reconstruction target.
We compute the mean squared error over masked support regions with valid ground truth, expressing the predictions and targets in the backbone's normalized output space,
\begin{equation}
    \mathcal{L}_{\mathrm{sup}}(\theta; k, m)
    =
    \frac{
        \sum_{p} m_p v_p
        \left\|
            \tilde{s}_{\theta,p}^{(k,m)} - y_{s,p}
        \right\|_2^2
    }{
        C \sum_{p} m_p v_p
    },
    \label{eq:refinement_loss}
\end{equation}
where $v_p \in \{0,1\}$ indicates whether the ground-truth output at pixel $p$ is valid, and $C$ is the number of output channels.
This objective supervises correction against the same ground-truth target across different predicted contexts, encouraging the model to handle the diverse biases exposed by the chain.

Starting from $\theta_0$, we optimize this objective by cycling through selected states from $\mathcal{B}$.
We denote the ordered list of selected state indices by $\mathcal{I}=(i_0,\ldots,i_{M-1})$, and use $k_t=i_{t\bmod M}$ at adaptation step $t$.
The masks follow a fixed schedule over complementary spatial partitions, exposing different support regions to supervision while retaining the remaining predicted regions as context.
The reconstructed support output at this step is denoted by $\tilde{s}_t=\tilde{s}_{\theta_t}^{(k_t,m_t)}$, matching Figure~\ref{fig:method}(b).
The prediction bank remains fixed during optimization, and gradients are computed only through the support reconstruction.
After refinement, the adapted parameters $\theta_T$ are used to predict the query output conditioned on the original support pair $(x_s, y_s)$, as shown in Figure~\ref{fig:method}(c).
Adaptation is performed independently for each query, with model parameters initialized from $\theta_0$ each time.

\begin{algorithm}[t]
\caption{Recursive Bias Exposure and Support-Supervised Refinement}
\label{alg:visual_recurse}
\begin{algorithmic}[1]
\Require Support example $(x_s,y_s)$ and query image $x_q$
\Require Pretrained parameters $\theta_0$
\Require Chain depth $K$, selected indices $\mathcal{I}$, steps $T$, rate $\eta$
\Ensure Adapted query prediction $\hat{y}_q^{\star}$
\Statex \textbf{Recursive Bias Exposure}
\State $q_0 \gets f_{\theta_0}(x_q \mid x_s,y_s)$
\State $s_0 \gets f_{\theta_0}(x_s \mid x_q,q_0)$
\State $\mathcal{B} \gets [(q_0,s_0)]$
\For{$k=1,\ldots,K$}
    \State $q_k \gets f_{\theta_0}(x_q \mid x_s,s_{k-1})$
    \State $s_k \gets f_{\theta_0}(x_s \mid x_q,q_k)$
    \State \Call{Append}{$\mathcal{B},(q_k,s_k)$}
\EndFor
\Statex
\Statex \textbf{Support-Supervised Refinement}
\State $M \gets |\mathcal{I}|$; initialize optimizer at $\theta_0$
\For{$t=0,\ldots,T-1$}
    \State $k_t \gets i_{t\bmod M}$
    \State $(q,s) \gets \mathcal{B}[k_t]$
    \State $m_t \gets \Call{MaskPattern}{t,k_t}$
    \State $\bar{s} \gets \mathcal{M}_{m_t}(s)$
    \State $z_t
        \gets \Call{Pack}{x_q,q,x_s,\bar{s}}$
    \State $\tilde{s}_t
        \gets \Call{SupportOutput}{f_{\theta_t}(z_t)}$
    \State $\mathcal{L}_t
        \gets \mathcal{L}_{\mathrm{sup}}(\theta_t;k_t,m_t)$ \Comment{Eq.~\ref{eq:refinement_loss}}
    \State $\theta_{t+1}
        \gets \Call{Update}{\theta_t,\nabla_{\theta_t}\mathcal{L}_t,\eta}$
\EndFor
\Statex
\State $\hat{y}_q^{\star}
    \gets f_{\theta_T}(x_q \mid x_s,y_s)$
\State \Return $\hat{y}_q^{\star}$
\end{algorithmic}
\end{algorithm}

%% file: sec/4_exp.tex
\section{Experiments}
\label{sec:exp}

\begin{figure*}[ht]
\centering
\includegraphics[width=1.0\textwidth]{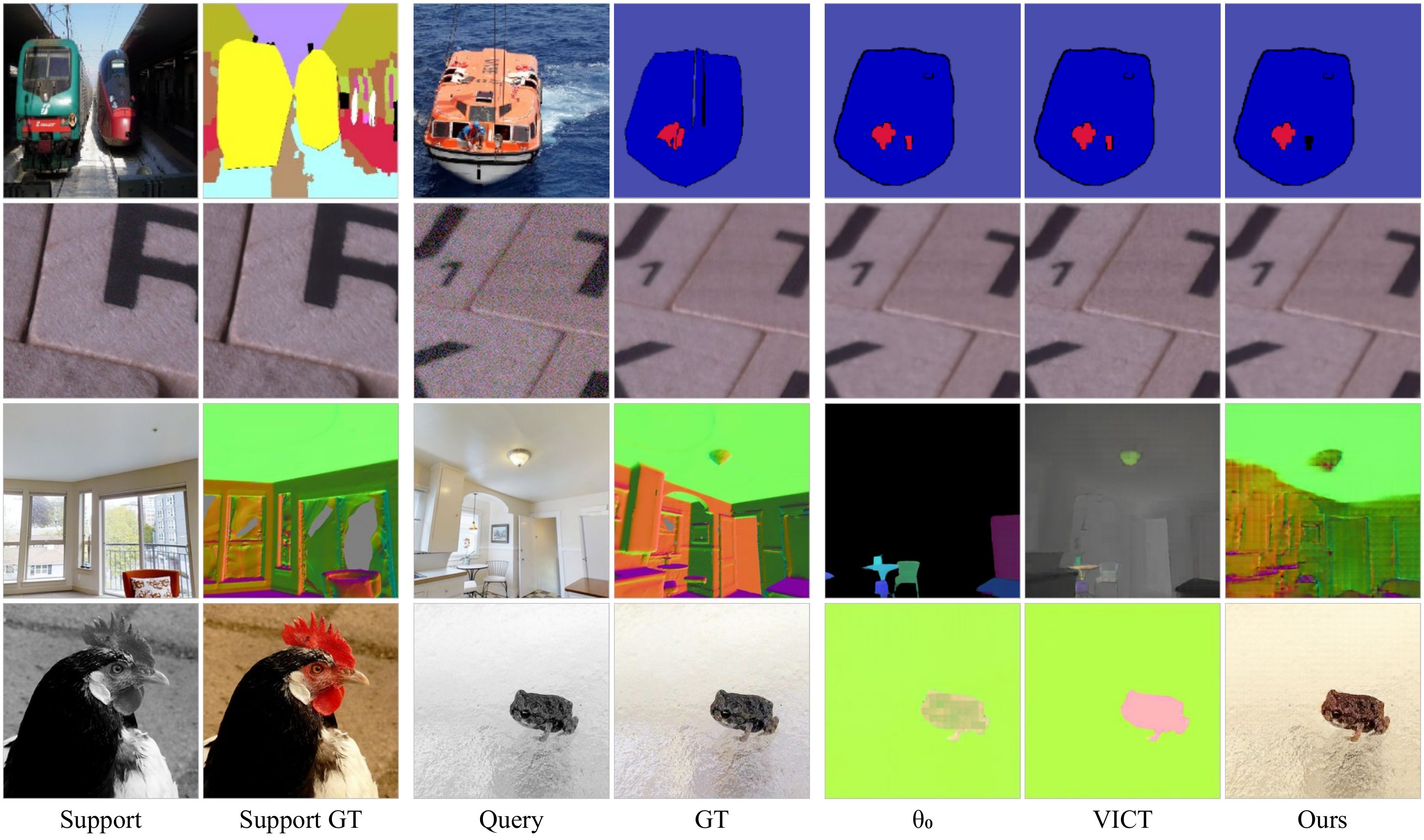}
\caption{\textbf{Qualitative comparison with Painter.}
Rows show panoptic segmentation, denoising, surface normal estimation, and colorization, from top to bottom.
Columns present the support input and ground truth, the query input and ground truth, and predictions from the pretrained model $\theta_0$, VICT, and our method.
For surface normal estimation and colorization, our method corrects task-inconsistent outputs and recovers predictions that better reflect the task demonstrated by the support example.}
\label{fig:painter_main}
\end{figure*}

\subsection{Experimental Settings}
\label{subsec:exp_settings}

\noindent \textbf{Models.}
We evaluate our approach on MAE-VQGAN~\cite{bar2022visual} and Painter~\cite{wang2023images}, two visual in-context learning models based on masked image modeling.
MAE-VQGAN predicts discrete visual tokens that are decoded into images, while Painter predicts task outputs directly in pixel space.
We use their publicly released pretrained checkpoints.

\noindent \textbf{Datasets and Metrics.}
For MAE-VQGAN, we evaluate foreground segmentation on PASCAL-$5^i$~\cite{shaban2017one}, image colorization on ImageNet~\cite{deng2009imagenet}, and six synthetic visual reasoning tasks introduced in Visual Prompting~\cite{bar2022visual}.
The reasoning tasks involve transformations of color, shape, and size, as well as their pairwise combinations.
We report intersection over union (IoU) for segmentation and visual reasoning, and normalized mean squared error (NMSE) for colorization.
The evaluation sets contain 1,868 segmentation episodes, 1,000 colorization episodes, and 100 episodes for each reasoning task.
We follow the visual prompting layouts with one support example for natural-image tasks and two support examples for visual reasoning.

For Painter, we evaluate image denoising on SIDD~\cite{abdelhamed2018high}, image colorization on ImageNet~\cite{deng2009imagenet}, and image deblurring on GoPro~\cite{nah2017deep}, using peak signal-to-noise ratio (PSNR).
We also evaluate panoptic segmentation on COCO~\cite{lin2014microsoft} using panoptic quality (PQ)~\cite{kirillov2019panoptic}, and surface normal estimation on Taskonomy~\cite{zamir2018taskonomy} using mean angular error.
We use 1,280 denoising examples, 5,000 COCO validation images, and fixed evaluation sets of 1,000 examples each for colorization, surface normals, and deblurring.
These tasks include both tasks seen during Painter pretraining, such as denoising and panoptic segmentation, and unseen tasks, such as colorization, surface normal estimation, and deblurring.

\noindent \textbf{Implementation Details.}
Each test episode starts from the pretrained model and uses support ground truth to supervise adaptation.
We adapt MAE-VQGAN using LoRA and update Painter's encoder, using AdamW for both models.
Unless otherwise specified, refinement cycles through states 0--4, with the prediction bank fixed throughout adaptation.
At each step, the visible regions of the support prediction provide context, and we compute the loss only over masked pixels with valid ground truth.

\subsection{Main Results}
\label{subsec:main_results}

\noindent \textbf{Quantitative Results.}
Table~\ref{tab:main_results} demonstrates the effectiveness of our method across visual reasoning, dense prediction, and image restoration tasks.
Our method improves over the pretrained models on all eight tasks for MAE-VQGAN and all five tasks for Painter.

\begin{table*}[t]
\centering
\caption{Test-time adaptation results on MAE-VQGAN~\cite{bar2022visual} and Painter~\cite{wang2023images}.
The best entries are shown in bold.}
\label{tab:main_results}
\setlength{\tabcolsep}{4pt}
\renewcommand{\arraystretch}{1.15}

\begin{tabular*}{\textwidth}{@{\extracolsep{\fill}}lcccccccc@{}}
\multicolumn{9}{l}{\textbf{(a) MAE-VQGAN}} \\
\toprule
& \multicolumn{2}{c}{Natural Images}
& \multicolumn{6}{c}{Visual Reasoning (IoU $\uparrow$)} \\
\cmidrule(lr){2-3}
\cmidrule(lr){4-9}
Method
& \shortstack{Segmentation\\IoU $\uparrow$}
& \shortstack{Colorization\\NMSE $\downarrow$}
& Color
& Shape
& Size
& \shortstack{Shape\\+ Color}
& \shortstack{Size\\+ Color}
& \shortstack{Size\\+ Shape} \\
\midrule
Original ($\theta_0$)
& 33.89
& 0.6810
& 40.93
& 19.10
& 10.83
& 19.79
& 18.26
& 8.65 \\
Ours
& \textbf{33.93}
& \textbf{0.6574}
& \textbf{50.25}
& \textbf{30.83}
& \textbf{11.73}
& \textbf{28.68}
& \textbf{22.97}
& \textbf{16.39} \\
\bottomrule
\end{tabular*}

\vspace{8pt}

\begin{tabular*}{\textwidth}{@{\extracolsep{\fill}}lccccc@{}}
\multicolumn{6}{l}{\textbf{(b) Painter}} \\
\toprule
Method
& \shortstack{Denoising\\PSNR (dB) $\uparrow$}
& \shortstack{Panoptic Seg.\\PQ $\uparrow$}
& \shortstack{Colorization\\PSNR (dB) $\uparrow$}
& \shortstack{Surface Normals\\Mean Angular Error ($^\circ$) $\downarrow$}
& \shortstack{Deblurring\\PSNR (dB) $\uparrow$} \\
\midrule
Original ($\theta_0$)
& 38.69
& 42.90
& 13.84
& 77.36
& 24.42 \\
Ours
& \textbf{38.73}
& \textbf{42.96}
& \textbf{18.53}
& \textbf{52.10}
& \textbf{24.52} \\
\bottomrule
\end{tabular*}
\end{table*}

For MAE-VQGAN, Table~\ref{tab:main_results}(a) shows clear gains in visual reasoning.
Shape and Color improve from 19.10 to 30.83 and from 40.93 to 50.25 IoU, respectively.
Gains also extend to multi-attribute tasks, including Size+Shape, which improves from 8.65 to 16.39 IoU.
Among the three paired transformations, Shape+Color shows the largest gain, with IoU increasing from 19.79 to 28.68.
On natural images, colorization NMSE decreases from 0.6810 to 0.6574, alongside a small gain in foreground segmentation.

For Painter, the largest improvements occur in colorization and surface normal estimation, as shown in Table~\ref{tab:main_results}(b).
Colorization PSNR increases from 13.84 to 18.53 dB, while surface normal error decreases from 77.36$^\circ$ to 52.10$^\circ$, with smaller gains in denoising, panoptic segmentation, and deblurring.
These gains on unseen tasks demonstrate how support-supervised refinement helps the model follow the input--output relationship specified by the examples.

\noindent \textbf{Qualitative Results.}
Figure~\ref{fig:painter_main} compares predictions from the original Painter model, VICT, and our method on four tasks.
The differences are especially visible in surface normal estimation and colorization, where the original model produces outputs that do not match the task demonstrated by the support pair.
For surface normals, our prediction recovers a spatially coherent arrangement of the ceiling, walls, and foreground structures, with orientations that more closely resemble the query ground truth.
For colorization, our method replaces the task-inconsistent green background and flat object appearance with more natural foreground and background colors while retaining the query's spatial structure.
The panoptic segmentation and denoising examples show more localized differences, consistent with the smaller quantitative gains on these tasks.
Together, these examples illustrate how adapting to the support target can improve both adherence to the demonstrated task and the appearance of the resulting predictions.

\subsection{Ablation Studies}
\label{subsec:ablations}

\begin{figure*}[t]
\centering
\includegraphics[width=1.0\textwidth]{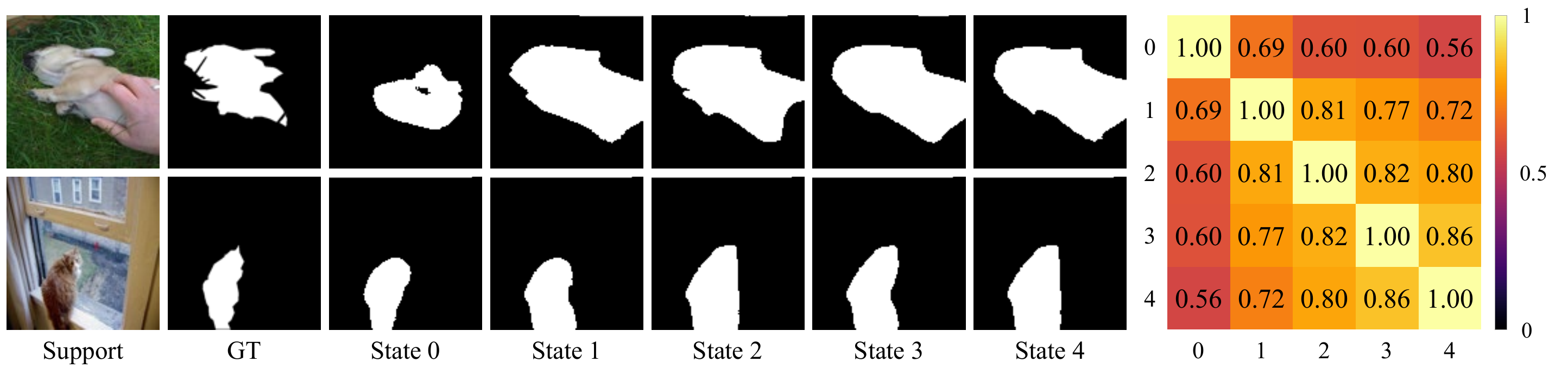}
\caption{\textbf{Bias diversity across recursive states.}
Left: support images, ground truth, and segmentation predictions at states 0--4, generated through recursive conditioning with fixed model parameters.
The predictions exhibit different object shapes and boundary errors despite sharing the same support.
Right: pairwise Pearson correlations between the states' pixel-wise error maps relative to ground truth, averaged over 20 segmentation examples.
These correlations show that recursive states produce related but distinct error patterns, providing diverse prediction biases for adaptation.}
\label{fig:bias_diversity}
\end{figure*}

\begin{figure*}[t]
\centering
\includegraphics[width=1.0\textwidth]{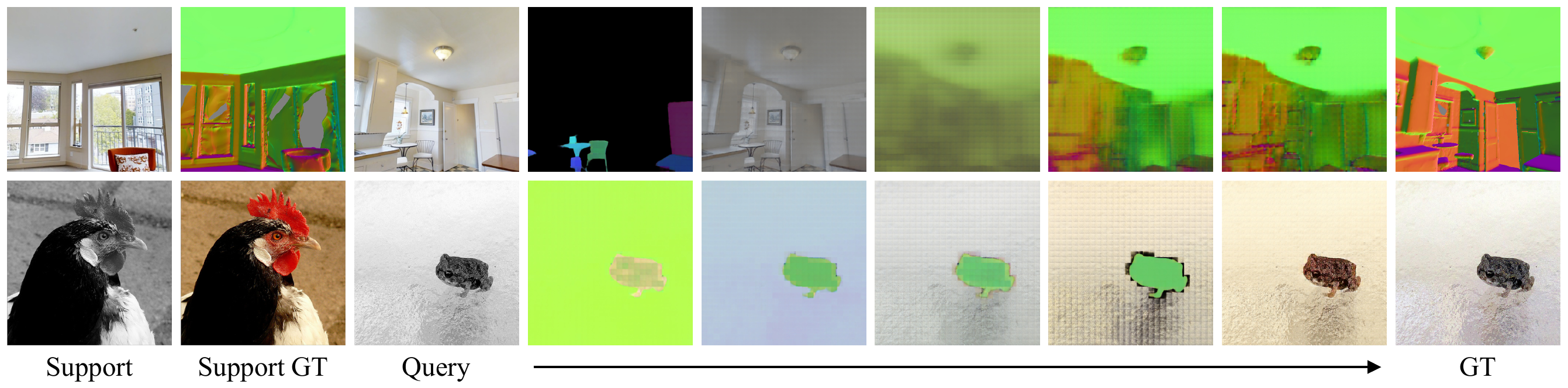}
\caption{\textbf{Evolution of query predictions during test-time adaptation.}
We visualize Painter predictions for surface normal estimation (top) and colorization (bottom).
With the support pair and query image fixed, our method updates the model to recover task-specific outputs, revealing scene geometry and restoring image appearance.
Selected predictions are arranged chronologically from initialization to the final adapted model, following the arrow.
Ground truth is shown in the rightmost column for reference.}
\label{fig:query_adaptation}
\end{figure*}

\begin{figure*}[!ht]
\centering
\begin{subfigure}[t]{0.32\textwidth}
    \centering
    \includegraphics[width=\linewidth]{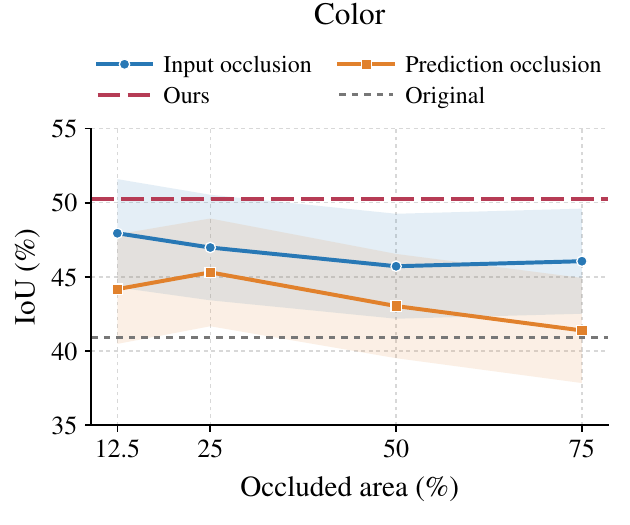}
    \caption{Color reasoning}
    \label{fig:bias_source_vp_color}
\end{subfigure}
\hfill
\begin{subfigure}[t]{0.32\textwidth}
    \centering
    \includegraphics[width=\linewidth]{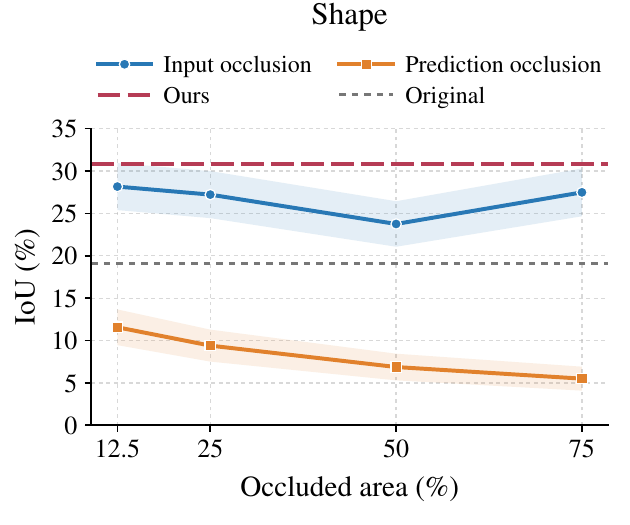}
    \caption{Shape reasoning}
    \label{fig:bias_source_vp}
\end{subfigure}
\hfill
\begin{subfigure}[t]{0.32\textwidth}
    \centering
    \includegraphics[width=\linewidth]{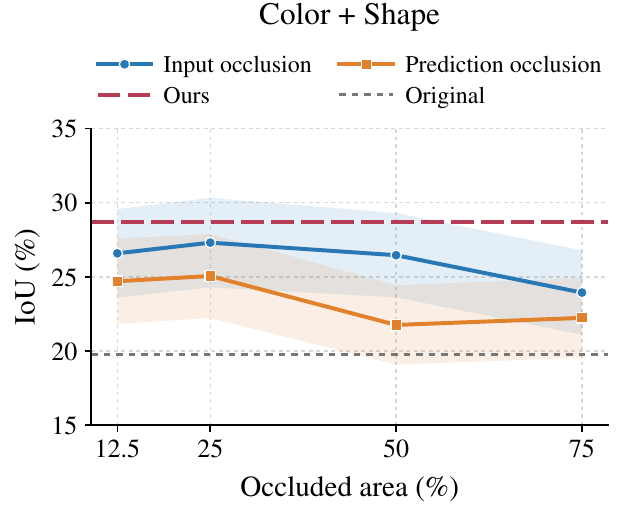}
    \caption{Shape + color reasoning}
    \label{fig:bias_source_vp_color_shape}
\end{subfigure}
\caption{\textbf{Comparison of context sources on visual reasoning with MAE-VQGAN.}
We compare recursive contexts with input and prediction occlusion under matched adaptation settings.
Curves show mean IoU over 100 episodes, with shading indicating $\pm1$ standard error.
Horizontal lines denote our method and the unadapted model.}
\label{fig:bias_source}
\end{figure*}

\begin{figure*}[!ht]
\centering
\begin{subfigure}[t]{0.48\textwidth}
    \centering
    \includegraphics[width=\linewidth]{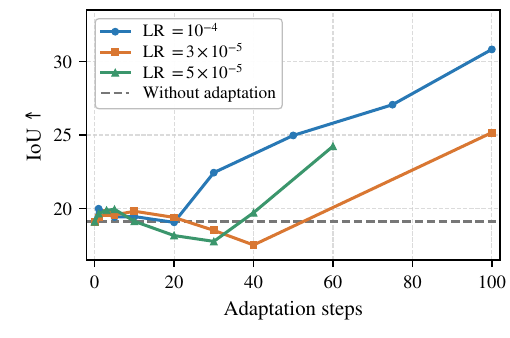}
    \caption{Shape reasoning}
    \label{fig:steps_vp_shape}
\end{subfigure}
\hfill
\begin{subfigure}[t]{0.48\textwidth}
    \centering
    \includegraphics[width=\linewidth]{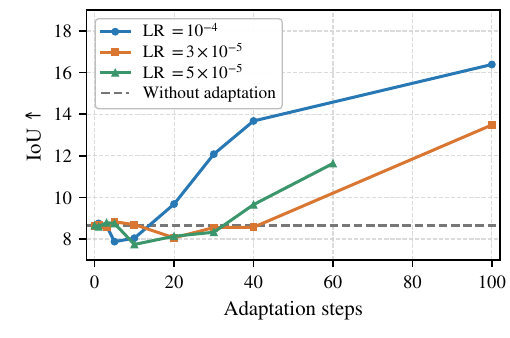}
    \caption{Size--shape reasoning}
    \label{fig:steps_vp_size_shape}
\end{subfigure}
\caption{Effect of adaptation steps and learning rate on visual reasoning with MAE-VQGAN.
Solid curves show our method at three learning rates, and dashed lines indicate the unadapted model.
Markers denote evaluated steps on the complete evaluation sets of 100 episodes per task.
The generated contexts and all other settings remain fixed within each task.
Higher IoU indicates better performance.}
\label{fig:adaptation_steps}
\end{figure*}

\noindent \textbf{Bias Diversity.}
We compare refinement with individual and combined recursive states on shape reasoning with MAE-VQGAN and surface normal estimation with Painter.
All variants use the same evaluation sets, learning rates, and adaptation steps within each task.
Table~\ref{tab:bias_diversity} shows that individual states yield different outcomes, while combining all five achieves the best mean performance on both tasks.
Relative to the initial state alone, multiple states improve shape reasoning from 24.76 to 30.83 IoU and reduce surface normal error from 53.11 to 52.08 degrees.
Among the five single-state variants, refinement with state 3 yields the highest shape IoU and the lowest angular error.
Compared with this variant, cycling through all five states improves IoU by 0.46 points and reduces angular error by $0.36^\circ$.
Figure~\ref{fig:bias_diversity} further shows that recursive support predictions differ in foreground coverage, object shape, and boundary placement despite sharing the same image and frozen model.
The correlation matrix summarizes pixel-wise error patterns over 20 segmentation examples, with off-diagonal correlations ranging from 0.56 to 0.86.
For example, the error map at state 4 correlates more strongly with that at state 3 ($r=0.86$) than with that at state 0 ($r=0.56$).
These related but distinct error patterns provide diverse conditions for refinement under the same support supervision.

\begin{table}[t]
\centering
\caption{Single-state and multi-state refinement on shape reasoning with MAE-VQGAN and surface normal estimation with Painter.
State 0 denotes the initial state.
All adapted variants use a learning rate of $10^{-4}$, with 100 adaptation steps for shape reasoning and 150 for surface normals.
Angular error is reported in degrees.}
\label{tab:bias_diversity}
\setlength{\tabcolsep}{5pt}
\begin{tabular}{@{}lcc@{}}
\toprule
Variant & Shape & Surface Normals \\
        & IoU $\uparrow$ & Angular Error $\downarrow$ \\
\midrule
Without adaptation & 19.10 & 77.36 \\
\midrule
Initial state only & 24.76 & 53.11 \\
State 1 only & 25.72 & 52.93 \\
State 2 only & 30.08 & 53.33 \\
State 3 only & 30.37 & 52.44 \\
State 4 only & 29.92 & 53.01 \\
\midrule
States 0, 2, 4 & 27.87 & 52.57 \\
States 0--4 (Ours) & \textbf{30.83} & \textbf{52.08} \\
\bottomrule
\end{tabular}
\end{table}

\noindent \textbf{Bias Source.}
We compare recursively generated contexts with contexts constructed through handcrafted block occlusion.
For input occlusion, we set randomly selected blocks of the support and query images to black and then use these images to generate the contexts.
For prediction occlusion, we apply the same operation directly to the initial support and query predictions.
We use a $4\times4$ grid with nominal occlusion ratios of $12.5\%$, $25\%$, $50\%$, and $75\%$.
Each baseline combines the clean initial state with four independently perturbed contexts, matching our method in context count, adaptation steps, and training settings.
The original support ground truth remains the supervision target, and we evaluate final query predictions using unoccluded inputs.
We evaluate color, shape, and shape--color reasoning with MAE-VQGAN on 100 episodes per task.
As shown in Figure~\ref{fig:bias_source}, occlusion effectiveness depends on its location and strength, with prediction occlusion causing pronounced degradation in shape reasoning as the occluded area increases.
At all four ratios, IoU on shape reasoning stays above the unadapted baseline with input occlusion and below it with prediction occlusion. On color and shape--color reasoning, both forms of occlusion improve IoU over the unadapted model, with input occlusion consistently yielding the larger gain.
Recursive contexts yield the highest mean IoU on all three tasks, outperforming both input and prediction occlusion across the tested occlusion ratios.

\noindent \textbf{Effect of Adaptation Steps.}
We examine how prediction quality changes with additional adaptation steps on shape and size--shape reasoning with MAE-VQGAN.
Figure~\ref{fig:adaptation_steps} reports results at learning rates of $3\times10^{-5}$, $5\times10^{-5}$, and $10^{-4}$, keeping the generated contexts and other settings fixed within each task.
At a learning rate of $10^{-4}$, increasing adaptation from 30 to 100 steps improves shape reasoning from 22.44 to 30.83 IoU and size--shape reasoning from 12.08 to 16.39 IoU.
On shape reasoning, IoU falls below the unadapted baseline at both smaller learning rates by step 30.
At $5\times10^{-5}$, IoU rises above the baseline by step 40, whereas at $3\times10^{-5}$ it falls further before recovering.
Among the three learning rates, $10^{-4}$ achieves the strongest final performance on both tasks.
These results indicate that the generated contexts can support continued learning over multiple updates, allowing the model to further exploit support supervision beyond the early stages of adaptation.

\noindent \textbf{Prediction Evolution During Refinement.}
Figure~\ref{fig:query_adaptation} visualizes how Painter's query predictions change as support-supervised adaptation proceeds.
The support pair and query image remain fixed throughout each trajectory, and we evaluate intermediate predictions using the original support ground truth as context.
For surface normal estimation, the model moves from a task-inconsistent output toward a normal map that distinguishes the ceiling and surrounding surfaces.
For colorization, the initially flat, unnatural colors give way to image structure and colors that better reflect the demonstrated task.
These examples complement the aggregate curves in Figure~\ref{fig:adaptation_steps} by showing the kinds of prediction changes refinement produces.
They also distinguish the two roles of iteration in our framework: the frozen prediction chain supplies varied contexts. At the same time, subsequent parameter updates use support supervision to improve the final query prediction.

%% file: sec/5_conclusion.tex
\section{Conclusion}
\label{sec:conclusion}

We presented Visual Recurse, a framework that uses visual in-context conditioning to expose and rectify self-induced prediction biases at test time.
By recursively exchanging predictions between support and query images, the model constructs diverse conditioning states from the original inputs without prescribing additional image or label perturbations.
The known support outputs then provide a shared supervision target for refinement across these states, after which the adapted model predicts the query using the original support examples.
Experiments with MAE-VQGAN and Painter show improvements across visual reasoning, dense prediction, and image restoration tasks.
Our analyses further examine the contributions of recursive states, context sources, and adaptation steps, alongside visualizations of the exposed biases and their correction.
These findings support learning from self-generated errors to adapt generalist vision models to specific tasks.

%% file: main.bib
@String(CVPR= {IEEE Conf. Comput. Vis. Pattern Recog.})

@String(ICCV= {Int. Conf. Comput. Vis.})

@String(ECCV= {Eur. Conf. Comput. Vis.})

@String(TOG= {ACM Trans. Graph.})

@String(ICLR = {Int. Conf. Learn. Represent.})

@String(CVPR  = {CVPR})

@String(ICCV  = {ICCV})

@String(ECCV  = {ECCV})

@String(TOG   = {ACM TOG})

@String(ICLR  = {ICLR})

@inproceedings{bar2022visual,
  title={Visual prompting via image inpainting},
  author={Bar, Amir and Gandelsman, Yossi and Darrell, Trevor and Globerson, Amir and Efros, Alexei},
  booktitle={NeurIPS},
  year={2022}
}

@inproceedings{wang2023images,
  title={Images speak in images: A generalist painter for in-context visual learning},
  author={Wang, Xinlong and Wang, Wen and Cao, Yue and Shen, Chunhua and Huang, Tiejun},
  booktitle={CVPR},
  year={2023},
}

@inproceedings{wang2023seggpt,
  title={Seggpt: Towards segmenting everything in context},
  author={Wang, Xinlong and Zhang, Xiaosong and Cao, Yue and Wang, Wen and Shen, Chunhua and Huang, Tiejun},
  booktitle={ICCV},
  year={2023},
}

@inproceedings{bai2024sequential,
  title={Sequential modeling enables scalable learning for large vision models},
  author={Bai, Yutong and Geng, Xinyang and Mangalam, Karttikeya and Bar, Amir and Yuille, Alan L and Darrell, Trevor and Malik, Jitendra and Efros, Alexei A},
  booktitle={CVPR},
  year={2024},
}

@inproceedings{guo2024data,
  title={Data-efficient large vision models through sequential autoregression},
  author={Hao, Zhiwei and Guo, Jianyuan and Wang, Chengcheng and Tang, Yehui and Wu, Han and Hu, Han and Han, Kai and Xu, Chang},
  booktitle={ICML},
  year={2024}
}

@inproceedings{xie2025test,
  title={Test-time visual in-context tuning},
  author={Xie, Jiahao and Tonioni, Alessio and Rauschmayr, Nathalie and Tombari, Federico and Schiele, Bernt},
  booktitle={CVPR},
  year={2025},
}

@inproceedings{sun2020test,
  title={Test-time training with self-supervision for generalization under distribution shifts},
  author={Sun, Yu and Wang, Xiaolong and Liu, Zhuang and Miller, John and Efros, Alexei and Hardt, Moritz},
  booktitle={ICML},
  year={2020},
}

@article{wang2020tent,
  title={Tent: Fully test-time adaptation by entropy minimization},
  author={Wang, Dequan and Shelhamer, Evan and Liu, Shaoteng and Olshausen, Bruno and Darrell, Trevor},
  journal={arXiv preprint arXiv:2006.10726},
  year={2020}
}

@inproceedings{zhang2022memo,
  title={Memo: Test time robustness via adaptation and augmentation},
  author={Zhang, Marvin and Levine, Sergey and Finn, Chelsea},
  booktitle={NeurIPS},
  year={2022}
}

@inproceedings{gandelsman2022test,
  title={Test-time training with masked autoencoders},
  author={Gandelsman, Yossi and Sun, Yu and Chen, Xinlei and Efros, Alexei},
  booktitle={NeurIPS},
  year={2022}
}

@article{wang2025visual,
  title={Visual Self-Refinement for Autoregressive Models},
  author={Wang, Jiamian and Zhou, Ziqi and Mummadi, Chaithanya Kumar and Dianat, Sohail and Rabbani, Majid and Rao, Raghuveer and Qiu, Chen and Tao, Zhiqiang},
  journal={arXiv preprint arXiv:2510.00993},
  year={2025}
}

@inproceedings{zheng2025chain,
  title={Chain-of-focus prompting: Leveraging sequential visual cues to prompt large autoregressive vision models},
  author={Zheng, Jiyang and Shen, Jialiang and Yao, Yu and Wang, Min and Yang, Yang and Wang, Dadong and Liu, Tongliang},
  booktitle={ICLR},
  year={2025}
}

@inproceedings{madaan2023self,
  title={Self-refine: Iterative refinement with self-feedback},
  author={Madaan, Aman and Tandon, Niket and Gupta, Prakhar and Hallinan, Skyler and Gao, Luyu and Wiegreffe, Sarah and Alon, Uri and Dziri, Nouha and Prabhumoye, Shrimai and Yang, Yiming and others},
  booktitle={NeurIPS},
  year={2023}
}

@inproceedings{zelikman2022star,
  title={Star: Bootstrapping reasoning with reasoning},
  author={Zelikman, Eric and Wu, Yuhuai and Mu, Jesse and Goodman, Noah},
  booktitle={NeurIPS},
  year={2022}
}

@inproceedings{zweiger2025self,
  title={Self-adapting language models},
  author={Zweiger, Adam and Pari, Jyo and Guo, Han and Kim, Yoon and Agrawal, Pulkit},
  booktitle={NeurIPS},
  year={2025}
}

@article{zhao2026value,
  title={The Value of Being Wrong: Self-Mined Visual In-Context Learning from Errors},
  author={Zhao, Shu and Yu, Tan},
  journal={arXiv preprint arXiv:2610.16977},
  year={2026}
}

@inproceedings{zhang2023makes,
  title={What makes good examples for visual in-context learning?},
  author={Zhang, Yuanhan and Zhou, Kaiyang and Liu, Ziwei},
  booktitle={NeurIPS},
  year={2023}
}

@inproceedings{wang2025embracing,
  title={Embracing collaboration over competition: Condensing multiple prompts for visual in-context learning},
  author={Wang, Jinpeng and Luo, Tianci and Zha, Yaohua and Feng, Yan and Luo, Ruisheng and Chen, Bin and Dai, Tao and Chen, Long and Wang, Yaowei and Xia, Shu-Tao},
  booktitle={CVPR},
  year={2025},
}

@article{xu2023improv,
  title={Improv: Inpainting-based multimodal prompting for computer vision tasks},
  author={Xu, Jiarui and Gandelsman, Yossi and Bar, Amir and Yang, Jianwei and Gao, Jianfeng and Darrell, Trevor and Wang, Xiaolong},
  journal={arXiv preprint arXiv:2312.01771},
  year={2023}
}

@inproceedings{wang2023context,
  title={In-context learning unlocked for diffusion models},
  author={Wang, Zhendong and Jiang, Yifan and Lu, Yadong and He, Pengcheng and Chen, Weizhu and Wang, Zhangyang and Zhou, Mingyuan and others},
  booktitle={NeurIPS},
  year={2023}
}

@article{chen2023improving,
  title={Improving in-context learning in diffusion models with visual context-modulated prompts},
  author={Chen, Tianqi and Liu, Yongfei and Wang, Zhendong and Yuan, Jianbo and You, Quanzeng and Yang, Hongxia and Zhou, Mingyuan},
  journal={arXiv preprint arXiv:2312.01408},
  year={2023}
}

@inproceedings{oorloff2025stable,
  title={Stable diffusion models are secretly good at visual in-context learning},
  author={Oorloff, Trevine and Sindagi, Vishwanath and Bandara, Wele Gedara Chaminda and Shafahi, Ali and Ghiasi, Amin and Prakash, Charan and Ardekani, Reza},
  booktitle={ICCV},
  year={2025},
}

@inproceedings{lai2025unleashing,
  title={Unleashing in-context learning of autoregressive models for few-shot image manipulation},
  author={Lai, Bolin and Juefei-Xu, Felix and Liu, Miao and Dai, Xiaoliang and Mehta, Nikhil and Zhu, Chenguang and Huang, Zeyi and Rehg, James M and Lee, Sangmin and Zhang, Ning and others},
  booktitle={CVPR},
  year={2025},
}

@article{halady2026quo,
  title={Quo Vadis, Visual In-Context Learning? A Unified Benchmark Across Domains and Tasks},
  author={Halady, Pradnya and Wei, Jiale and Marinov, Zdravko and Jaus, Alexander and Rei{\ss}, Simon},
  journal={arXiv preprint arXiv:2606.10967},
  year={2026}
}

@inproceedings{najdenkoska2024context,
  title={Context diffusion: In-context aware image generation},
  author={Najdenkoska, Ivona and Sinha, Animesh and Dubey, Abhimanyu and Mahajan, Dhruv and Ramanathan, Vignesh and Radenovic, Filip},
  booktitle={ECCV},
  year={2024},
}

@article{gu2024analogist,
  title={Analogist: Out-of-the-box visual in-context learning with image diffusion model},
  author={Gu, Zheng and Yang, Shiyuan and Liao, Jing and Huo, Jing and Gao, Yang},
  journal={ACM Transactions on Graphics (TOG)},
  year={2024},
}

@inproceedings{li2025visualcloze,
  title={Visualcloze: A universal image generation framework via visual in-context learning},
  author={Li, Zhong-Yu and Du, Ruoyi and Yan, Juncheng and Zhuo, Le and Li, Zhen and Gao, Peng and Ma, Zhanyu and Cheng, Ming-Ming},
  booktitle={ICCV},
  year={2025},
}

@article{jiang2025personalized,
  title={Personalized vision via visual in-context learning},
  author={Jiang, Yuxin and Gu, Yuchao and Song, Yiren and Tsang, Ivor and Shou, Mike Zheng},
  journal={arXiv preprint arXiv:2509.25172},
  year={2025}
}

@article{li2026viral,
  title={VIRAL: Visual In-Context Reasoning via Analogy in Diffusion Transformers},
  author={Li, Zhiwen and Duan, Zhongjie and Ye, Jinyan and Chen, Cen and Chen, Daoyuan and Li, Yaliang and Chen, Yingda},
  journal={arXiv preprint arXiv:2602.03210},
  year={2026}
}

@article{liu2023unifying,
  title={Unifying image processing as visual prompting question answering},
  author={Liu, Yihao and Chen, Xiangyu and Ma, Xianzheng and Wang, Xintao and Zhou, Jiantao and Qiao, Yu and Dong, Chao},
  journal={arXiv preprint arXiv:2310.10513},
  year={2023}
}

@inproceedings{chen2024learning,
  title={Learning a low-level vision generalist via visual task prompt},
  author={Chen, Xiangyu and Liu, Yihao and Pu, Yuandong and Zhang, Wenlong and Zhou, Jiantao and Qiao, Yu and Dong, Chao},
  booktitle={ACM MM},
  year={2024}
}

@inproceedings{guo2024context,
  title={In-context matting},
  author={Guo, He and Ye, Zixuan and Cao, Zhiguo and Lu, Hao},
  booktitle={CVPR},
  year={2024},
}

@article{zhang2024video,
  title={Video in-context learning: Autoregressive transformers are zero-shot video imitators},
  author={Zhang, Wentao and Guo, Junliang and He, Tianyu and Zhao, Li and Xu, Linli and Bian, Jiang},
  journal={arXiv preprint arXiv:2407.07356},
  year={2024}
}

@inproceedings{sun2025x,
  title={X-Prompt: Generalizable Auto-Regressive Visual Learning with In-Context Prompting},
  author={Sun, Zeyi and Chu, Ziyang and Zhang, Pan and Wu, Tong and Zang, Yuhang and Dong, Xiaoyi and Xiong, Yuanjun and Lin, Dahua and Wang, Jiaqi},
  booktitle={ICCV},
  year={2025},
}

@inproceedings{lin2025realgeneral,
  title={Realgeneral: Unifying visual generation via temporal in-context learning with video models},
  author={Lin, Yijing and Huang, Mengqi and Zhuang, Shuhan and Mao, Zhendong},
  booktitle={ICCV},
  year={2025},
}

@article{ye2025unic,
  title={Unic: Unified in-context video editing},
  author={Ye, Zixuan and He, Xuanhua and Liu, Quande and Wang, Qiulin and Wang, Xintao and Wan, Pengfei and Zhang, Di and Gai, Kun and Chen, Qifeng and Luo, Wenhan},
  journal={arXiv preprint arXiv:2506.04216},
  year={2025}
}

@article{sun2025exploring,
  title={Exploring effective factors for improving visual in-context learning},
  author={Sun, Yanpeng and Chen, Qiang and Wang, Jian and Wang, Jingdong and Li, Zechao},
  journal={IEEE Transactions on Image Processing},
  year={2025},
  publisher={IEEE}
}

@inproceedings{suo2024rethinking,
  title={Rethinking and improving visual prompt selection for in-context learning segmentation},
  author={Suo, Wei and Lai, Lanqing and Sun, Mengyang and Zhang, Hanwang and Wang, Peng and Zhang, Yanning},
  booktitle={ECCV},
  year={2024},
}

@inproceedings{xu2024towards,
  title={Towards global optimal visual in-context learning prompt selection},
  author={Xu, Chengming and Liu, Chen and Wang, Yikai and Yao, Yuan and Fu, Yanwei},
  booktitle={NeurIPS},
  year={2024}
}

@inproceedings{zhang2024instruct,
  title={Instruct me more! random prompting for visual in-context learning},
  author={Zhang, Jiahao and Wang, Bowen and Li, Liangzhi and Nakashima, Yuta and Nagahara, Hajime},
  booktitle={WACV},
  year={2024},
}

@article{zhang2025panicl,
  title={Panicl: Mitigating over-reliance on single prompt in visual in-context learning},
  author={Zhang, Jiahao and Wang, Bowen and Liu, Hong and Nakashima, Yuta and Nagahara, Hajime},
  journal={arXiv preprint arXiv:2509.21926},
  year={2025}
}

@article{luo2026prompthub,
  title={PromptHub: Enhancing Multi-Prompt Visual In-Context Learning with Locality-Aware Fusion, Concentration and Alignment},
  author={Luo, Tianci and Wang, Jinpeng and Qin, Shiyu and Lian, Niu and Feng, Yan and Chen, Bin and Yuan, Chun and Xia, Shu-Tao},
  journal={arXiv preprint arXiv:2603.18891},
  year={2026}
}

@inproceedings{hojel2024finding,
  title={Finding visual task vectors},
  author={Hojel, Alberto and Bai, Yutong and Darrell, Trevor and Globerson, Amir and Bar, Amir},
  booktitle={ECCV},
  year={2024},
}

@inproceedings{wang2026diffusion,
  title={Diffusion Guided Chain-of-Vision for Large Autoregressive Vision Models},
  author={Wang, Xinyang and Zheng, Kecheng and Zhu, Minfeng and Wu, Wei and Lu, Fan and Zhai, Wei and Chen, Wei},
  booktitle={CVPR},
  year={2026}
}

@article{shaban2017one,
  title={One-shot learning for semantic segmentation},
  author={Shaban, Amirreza and Bansal, Shray and Liu, Zhen and Essa, Irfan and Boots, Byron},
  journal={arXiv preprint arXiv:1709.03410},
  year={2017}
}

@inproceedings{deng2009imagenet,
  title={Imagenet: A large-scale hierarchical image database},
  author={Deng, Jia and Dong, Wei and Socher, Richard and Li, Li-Jia and Li, Kai and Fei-Fei, Li},
  booktitle={CVPR},
  year={2009},
}

@inproceedings{lin2014microsoft,
  title={Microsoft coco: Common objects in context},
  author={Lin, Tsung-Yi and Maire, Michael and Belongie, Serge and Hays, James and Perona, Pietro and Ramanan, Deva and Doll{\'a}r, Piotr and Zitnick, C Lawrence},
  booktitle={ECCV},
  year={2014},
}

@inproceedings{kirillov2019panoptic,
  title={Panoptic segmentation},
  author={Kirillov, Alexander and He, Kaiming and Girshick, Ross and Rother, Carsten and Doll{\'a}r, Piotr},
  booktitle={CVPR},
  year={2019},
}

@inproceedings{abdelhamed2018high,
  title={A high-quality denoising dataset for smartphone cameras},
  author={Abdelhamed, Abdelrahman and Lin, Stephen and Brown, Michael S},
  booktitle={CVPR},
  year={2018},
}

@inproceedings{zamir2018taskonomy,
  title={Taskonomy: Disentangling task transfer learning},
  author={Zamir, Amir R and Sax, Alexander and Shen, William and Guibas, Leonidas J and Malik, Jitendra and Savarese, Silvio},
  booktitle={CVPR},
  year={2018}
}

@inproceedings{nah2017deep,
  title={Deep multi-scale convolutional neural network for dynamic scene deblurring},
  author={Nah, Seungjun and Hyun Kim, Tae and Mu Lee, Kyoung},
  booktitle={CVPR},
  year={2017}
}
